\documentclass[letterpaper]{article} 
\usepackage{aaai2026}  
\usepackage{times}  
\usepackage{helvet}  
\usepackage{courier}  
\usepackage[hyphens]{url}  
\usepackage{graphicx} 
\usepackage{natbib}  
\usepackage{caption} 
\usepackage{algorithm}
\usepackage{algorithmic}

\usepackage{newfloat}
\usepackage{listings}
\DeclareCaptionStyle{ruled}{labelfont=normalfont,labelsep=colon,strut=off} 
\floatstyle{ruled}
\newfloat{listing}{tb}{lst}{}
\floatname{listing}{Listing}
\title{DERM-Clu: A Diffusion-based Explainable Representation Model using Clustering for Skin Lesion Classification}
\author{
    Suparshva Jain, Amit Sangroya, Lovekesh Vig
}
\affiliations{
    TCS Research\\

    New Delhi, India\\
    \{suparshva.jain, amit.sangroya, lovekesh.vig\}@tcs.com
}

\usepackage{bibentry}

\begin{document}

\maketitle

\begin{abstract}
Accurate and interpretable clinical decision support is critical in dermatology, particularly for melanoma classification. We propose an inherently explainable framework that combines generative modeling and clustering to produce clinically meaningful concept representations. Specifically, we employ a diffusion-based autoencoder to learn rich latent embeddings from dermoscopic images, capturing nuanced visual patterns associated with melanoma and benign lesions. These embeddings are subsequently clustered to generate concept vectors, each corresponding to a distinct clinical feature or phenotype. Physicians can interactively select relevant concept vectors from a small set of representative examples, enabling a transparent and human-understandable rationale for the final classification decision. Our approach bridges the gap between high-performance deep learning models and clinical interpretability, offering a novel paradigm for explainable melanoma diagnosis that aligns model outputs with expert reasoning. Experimental results demonstrate that the method not only achieves competitive classification accuracy but also provides intuitive explanations that can support informed clinical decision-making.
\end{abstract}


\section{Introduction}

Melanoma, the most aggressive form of skin cancer, arises from the malignant transformation of melanocytes and remains a significant global health challenge.
Despite accounting for only about 1\% of all skin cancers, melanoma is responsible for the majority of skin cancer--related deaths, with incidence rates continuing to rise in many parts of the world~\cite{siegel2025cancer}.
The prognosis for melanoma is closely tied to the stage at diagnosis: while patients with localized disease enjoy a 5-year survival rate exceeding 99\%, those with distant metastases face a survival rate of less than 30\%~\cite{acs2025cancer}.
This stark disparity underscores the critical importance of early detection, which not only improves patient outcomes but also reduces the economic and emotional burden of advanced disease.

Early identification of melanoma relies on the recognition of suspicious cutaneous lesions.
The \textbf{ABCD rule}---a widely used mnemonic for \textit{Asymmetry}, \textit{Border irregularity}, \textit{Color variegation}, and \textit{Diameter} greater than 6~mm---serves as a foundational tool for both clinicians and patients~\cite{friedman1985early}.
For more detailed assessment, the \textbf{7-point checklist} assigns scores based on major and minor criteria, including changes in size, shape, or color, and the presence of inflammation or oozing~\cite{argenziano1998epiluminescence}.
\textbf{Dermoscopy}, a non-invasive imaging technique, further enhances diagnostic accuracy by revealing sub-surface features not visible to the naked eye, such as atypical pigment networks and vascular patterns~\cite{menzies1996sensitivity}.

Despite the effectiveness of these clinical methods, their application is subject to inter-observer variability and depends on the availability of specialized expertise.
The integration of \textbf{explainable artificial intelligence (XAI)} into melanoma detection has emerged as a promising solution to these challenges.
XAI models, particularly those based on deep learning, can analyze dermoscopic images with high sensitivity and specificity, often matching or surpassing the performance of expert dermatologists~\cite{esteva2017dermatologist}.
Crucially, XAI provides interpretable outputs, such as attention heatmaps or feature-importance maps, which highlight the specific characteristics (e.g., asymmetry, atypical pigment networks) that influenced the model’s prediction.
This transparency is essential for clinical adoption, as it allows clinicians to understand and trust AI-assisted diagnoses~\cite{tschandl2020human}.
The synergy between clinical expertise and explainable AI holds significant potential to revolutionize melanoma detection, enabling earlier and more accurate diagnoses, particularly in resource-limited settings.
This paper explores the current landscape of melanoma detection methods, the advancements in explainable AI, and the opportunities and challenges associated with their integration into clinical practice~\cite{jain2025difcluegeneratingcounterfactualexplanations}.

\noindent
\textbf{Contributions.}
The key contributions of this study are summarized as follows:

\begin{itemize}
    \item \textbf{Inherently explainable framework for melanoma detection.}
    We propose a novel system that leverages the structured latent space of Diffusion Autoencoders (DiffAE) to enable few-shot, concept-level interpretability in dermoscopic image analysis.
    Unlike post-hoc explanation techniques, our approach is inherently transparent, as interpretability arises directly from the generative representation itself.

    \item \textbf{Semi-supervised clustering for concept discovery.}
    We introduce a per-feature two-component Gaussian Mixture Model (GMM) initialized with a small number of labeled samples (10 positive and 10 negative).
    This design allows the model to isolate discriminative latent features that align with clinically relevant attributes such as pigmentation irregularity, asymmetry, and textural heterogeneity.

    \item \textbf{Counterfactual and quantitative interpretability.}
    By training linear probes on GMM-derived pseudo-labels, we obtain interpretable latent directions that support counterfactual generation and feature-level attribution.
    These concept vectors reveal how specific visual factors influence model predictions and can assist clinicians in understanding why a lesion is classified as malignant or benign.

\end{itemize}
\section{Related Work}
\subsection{Semi-Supervised Learning in Medical Imaging}
Obtaining large-scale, pixel-level annotations for medical images is prohibitively expensive and time-consuming, motivating the adoption of semi-supervised learning (SSL) strategies that leverage abundant unlabeled data alongside limited labeled samples. Recent surveys \cite{info15050246,jiao2023} categorize SSL approaches into consistency regularization, pseudo-labeling, adversarial training, and hybrid frameworks. Consistency-based methods, such as Mean Teacher and FixMatch, enforce prediction stability under perturbations and have been widely adapted for segmentation and classification tasks in healthcare \cite{Li2024MeanTeacher,sohn2020fixmatch}. For example, dynamic teacher-student models with exponential moving average updates have achieved near-supervised performance on MRI segmentation using only 20\% labeled data \cite{Li2024MeanTeacher}. Similarly, pseudo-labeling has been enhanced through uncertainty-aware selection and contrastive learning to improve reliability and representation quality \cite{Basak_2023_CVPR,zheng2024ucpl}. Recent works also integrate shape priors and anatomical constraints to regularize pseudo-labels in ultrasound segmentation, mitigating implausible predictions \cite{chen2025shapeprior}. Beyond segmentation, SSL has been extended to classification under realistic conditions such as open-set distributions and class imbalance, using semantic clustering and dual-balanced classifiers \cite{li2025realisticssl}. These advances collectively demonstrate that SSL can substantially reduce annotation costs while maintaining competitive accuracy, though challenges remain in handling noisy pseudo-labels, domain shifts, and rare clinical features.

\subsection{Explainability via Concepts and Prototypes}
Deep learning models for medical imaging, including dermatology, often operate as black boxes, limiting their adoption in clinical workflows due to the absence of transparent reasoning. To address this, concept-based interpretability approaches have emerged, aiming to align model decisions with human-understandable attributes.

Early work such as TCAV (Testing with Concept Activation Vectors) introduced a quantitative framework for measuring the influence of user-defined concepts on model predictions using directional derivatives in activation space \cite{kim2018inter}. Building on this idea, Lucieri et al. demonstrated the feasibility of applying CAVs to skin lesion classifiers, verifying that networks encode clinically relevant dermoscopic concepts and utilize them during decision-making \cite{Lucieri_2020}. Similarly, Patrício et al. proposed a coherence-driven concept encoder that enforces spatial consistency of concept activations, improving interpretability without requiring additional annotations \cite{patricio2023coherent}. These methods highlight the potential of concept-level reasoning for bridging the gap between model predictions and expert understanding.

Beyond post-hoc analysis, inherently interpretable architectures have been explored. Wickramanayake et al. introduced Guided Concept Learning, which integrates a concept layer into CNNs to jointly optimize prediction accuracy and semantic alignment, enabling models to learn concepts consistent with human perception \cite{wickramanayake2021}. More recently, Bie et al. proposed MICA, a multi-level image-concept alignment framework that aligns visual features with clinical concepts at multiple granularities, offering both textual and visual explanations while maintaining competitive diagnostic performance \cite{bie2024mica}. These approaches advance the field by embedding interpretability into the model design rather than relying solely on post-hoc explanations.

Prototype-based models represent another line of research for interpretable decision-making. ProtoPNet \cite{chen2019lookslikethatdeep} and ProtoTree \cite{nauta2021proto} associate predictions with prototypical image patches, enabling case-based reasoning akin to clinical practice. Extensions of these models have been applied to medical imaging, demonstrating their ability to provide globally interpretable decision paths and localized evidence for predictions.

Collectively, these works underscore the growing emphasis on concept-centric and prototype-driven interpretability in medical AI. However, challenges remain in ensuring concept disentanglement, scalability to diverse datasets, and integration with clinician-in-the-loop workflows—issues that our proposed framework addresses through diffusion-based latent representations and interactive concept selection.

\subsection{Counterfactual Explanations in Healthcare}
Counterfactual explanations have gained traction as a means to improve transparency and trust in AI-driven clinical decision support. Unlike saliency maps, which highlight regions correlated with predictions, counterfactuals demonstrate minimal changes to an input that alter the model’s decision, offering actionable insights for clinicians. Generative approaches based on GANs and VAEs have been explored to synthesize realistic counterfactuals in medical imaging \cite{singla2020explanationprogressiveexaggeration,vanlooveren2020}, but these methods often struggle with identity preservation and disentanglement of clinically relevant features. Recent work leverages diffusion-based models to produce high-fidelity, semantically controlled perturbations, enabling interpretable edits aligned with domain knowledge \cite{preechakul2022diffae,zhang2025}. In dermatology, concept-driven counterfactuals have been proposed to visualize how specific dermoscopic attributes influence melanoma risk, bridging the gap between black-box predictions and expert reasoning \cite{Lucieri_2020,patricio2023coherent}. Our framework builds on these advances by integrating diffusion autoencoders with concept activation vectors to generate clinically meaningful, realistic counterfactuals that support physician-in-the-loop decision-making.

\section{Methodology}

\subsection{Overview}
We propose a semi-supervised framework for interpretable melanoma feature discovery that leverages the latent representations learned by \textbf{Diffusion Autoencoders (DiffAE)} and per-feature \textbf{Gaussian Mixture Modeling (GMM)}. 
The objective is to identify a small set of disentangled, clinically meaningful latent factors that differentiate melanoma from benign lesions, and to visualize these factors through counterfactual generation.

Each latent dimension (or projection) from the DiffAE encoder is probed independently by fitting a two-component GMM, representing positive and negative feature expressions.
Initialization of these clusters is guided by a small set of labeled samples (\emph{10 melanoma} and \emph{10 benign}) to introduce weak supervision.
The resulting cluster assignments are then used as pseudo-labels to train a linear classifier, whose weight vector provides a single interpretable direction along which counterfactual explanations can be generated.

\subsection{Latent Representation via Diffusion Autoencoders}

Diffusion Autoencoders (DiffAE) \cite{preechakul2022diffae} are generative autoencoders that replace the traditional deterministic decoder with a conditional diffusion model. 
Given an image $x$, the encoder $E_\phi$ produces a semantic latent representation $z = E_\phi(x)$, which captures the high-level structural and chromatic attributes of the input.
A conditional diffusion decoder $D_\theta$ reconstructs the image by progressively denoising a stochastic variable conditioned on $z$.

This architecture yields a representation space with three key properties:
\begin{enumerate}
    \item \textbf{Smoothness and local linearity:} Nearby latent points correspond to perceptually similar lesions, enabling interpretable traversals.
    \item \textbf{Decodability:} Each latent vector can be deterministically decoded to a realistic dermoscopic image, allowing counterfactual synthesis.
    \item \textbf{Semantic structure:} The latent coordinates capture independent visual factors such as pigmentation, border irregularity, and textural variation.
\end{enumerate}

These properties make the DiffAE latent space particularly well-suited for clustering and interpretable feature discovery.

\subsection{Clustering with Gaussian Mixture Modeling}

Instead of clustering the latent space jointly, we perform binary clustering for each latent feature separately.
For each latent coordinate $z^{(j)}$, we fit a two-component Gaussian Mixture Model:
\begin{equation}
    p(z^{(j)}) = \pi_1 \mathcal{N}(\mu_1, \sigma_1^2) + \pi_2 \mathcal{N}(\mu_2, \sigma_2^2),
\end{equation}
where one component ideally captures the \emph{melanoma-positive} feature expression and the other captures the \emph{negative} expression.

To guide the clustering, we initialize component means using 10 melanoma (positive) and 10 benign (negative) samples:
\begin{equation}
    \mu_1^{(0)} = \frac{1}{10}\sum_{i \in P} z_i^{(j)}, \quad
    \mu_2^{(0)} = \frac{1}{10}\sum_{i \in N} z_i^{(j)},
\end{equation}
where $P$ and $N$ are the index sets for positive and negative anchor samples.
The expectation-maximization (EM) algorithm then refines the parameters $(\pi_k, \mu_k, \sigma_k^2)$.
This initialization acts as weak supervision, ensuring that the clustering aligns approximately with known class structure while still allowing the model to adjust boundaries based on the latent distribution.

\subsection{Linear Classifier and Feature Direction Extraction}

Once the GMM converges, soft cluster assignments are converted into hard pseudo-labels:
\begin{equation}
    y_i^{(j)} = \arg\max_{k \in \{1,2\}} p_k(z_i^{(j)}).
\end{equation}
A linear classifier (logistic regression) is trained on the latent encodings $z_i$ using these pseudo-labels.
The resulting weight vector $w^{(j)}$ defines a discriminative direction in the latent space corresponding to the $j^{th}$ feature:
\begin{equation}
    f^{(j)}(z) = (w^{(j)})^\top z + b^{(j)}.
\end{equation}
This linear probe identifies how the global latent representation shifts between the two discovered subgroups.

\subsection{Counterfactual Generation and Interpretation}

Given an input latent vector $z_i$, counterfactual examples can be generated by traversing along the learned feature direction:
\begin{equation}
    z_{i,cf}^{(j)} = z_i + \alpha w^{(j)},
\end{equation}
where $\alpha$ controls the intensity of the feature expression.
Decoding $z_{i,cf}^{(j)}$ through the DiffAE decoder yields:
\begin{equation}
    x_{i,cf}^{(j)} = D_\theta(z_{i,cf}^{(j)}),
\end{equation}
producing realistic dermoscopic counterfactuals that visualize how the lesion appearance would change as the $j^{th}$ feature becomes more or less pronounced.

This enables clinicians and researchers to directly observe which visual attributes the model associates with malignancy risk.






\section{Experiments}
\subsection{Experimental Setup}
\subsubsection{Data and Model:}
We first \emph{pretrain} a \textbf{Diffusion Autoencoder (DiffAE)} on the \textbf{ISIC 2019} dataset to learn robust, semantically meaningful latent representations across diverse skin lesion types. The DiffAE is trained for \textbf{300{,}000 steps} with a batch size of $32$. After pretraining, all downstream experiments are conducted on \textbf{Derm7pt}, which provides \emph{concept-level} annotations (e.g., pigment network, blue--white veil, streaks) in addition to melanoma labels. Derm7pt images are resized to $64 \times 64$ and normalized prior to encoding. For the supervised baseline, we train a \textbf{ResNet-50} classifier on Derm7pt using cross-entropy loss for $50$ epochs with Adam (learning rate $1\times10^{-4}$, batch size $32$).

\subsubsection{DERM-Clu Implementation:}
To discover clinically meaningful concepts, we apply \textbf{feature-wise Gaussian Mixture Model (GMM)} clustering in the latent space learned by DiffAE. For each dermoscopic feature, we create two clusters—one representing the positive presence of the feature and one representing its absence. Cluster centroids are initialized using $10$ positive and $10$ negative samples per feature, ensuring that clustering aligns with expert-defined concepts. Here we have 11 dermosospic feature and the melenoma treated as an additional feature (the features of Derm7pt are explained in Appendix section). The idea is the melanoma would act as our classification label and the 11 dermoscopic features would help us to understand the melanoma classification. This feature-wise clustering enables extraction of \textbf{Concept Activation Vectors (CAVs)} that capture directions corresponding to specific dermoscopic attributes.

\subsubsection{Counterfactual Explanation Generation:}
Using the extracted CAVs, we generate counterfactuals by perturbing latent codes along the target concept direction at three intensity levels, $\alpha \in \{10, 25, 40\}$. These perturbations progressively amplify the target feature while preserving the overall lesion identity and background structure, providing interpretable visual explanations of how specific dermoscopic attributes influence melanoma predictions.

\subsubsection{Evaluation:}
We evaluate the approach using three complementary criteria:
\begin{enumerate}
    \item \textbf{Clustering vs.\ Supervised Baseline:} Compare \emph{feature-wise accuracy} and \emph{F1-score} of GMM-derived pseudo-labels to predictions from the supervised ResNet-50.
    \item \textbf{Concept Faithfulness:} Verify that CAVs manipulate the intended features by measuring \emph{classification score changes} as $\alpha$ increases, expecting monotonic trends for the edited concept and melanoma.
    \item \textbf{Realism of Counterfactuals:} Compute the \emph{Fr\'echet Inception Distance (FID)} between perturbed images and the Derm7pt distribution to assess perceptual realism.
\end{enumerate}

\subsection{Comparison with Supervised Classification}

To demonstrate the effectiveness of our approach in identifying features and generating accurate pseudo-labels, we compare it against a ResNet model trained in a fully supervised manner to detect these features. This comparison allows us to evaluate the overall performance of our Gaussian Mixture Model (GMM)-based clustering method, given only 10 positive and 10 negative examples.
Our findings indicate that clustering enables effective separation of most features. This is clearly illustrated in Table~\ref{table_accuracy_f1}, which shows that even with minimal supervision, our GMM-based clustering—initialized with a small set of labeled examples—produces pseudo-labels that closely approximate those generated by the supervised ResNet model. This is particularly valuable, as these pseudo-labels allow us to extract Concept Activation Vectors (CAVs), which are essential for providing users with counterfactual explanations.

However, we observe that in certain cases, the CAVs derived from our clustering approach do not yield strong feature representations. This may be attributed to the difficulty of capturing more subtle features through clustering alone, especially when more prominent features dominate the representation space and obscure the subtler ones.

On average, the GMM-based clustering approach achieves an accuracy of approximately 76.5\% and an F1 score of 0.58, compared to 84.5\% accuracy and an F1 score of 0.67 from the supervised ResNet model. This reflects a relatively small performance gap, particularly considering the minimal supervision involved in the clustering method. Notably, features such as VS\_linear and RS\_white exhibit near-parity in accuracy, underscoring the potential of our approach for effective feature discovery in low-label regimes. Further, for the melanoma classification we are able to achieve a \textbf{sensitivity of 0.55} and \textbf{specificity of 0.86}, the sensitivity is comparable to \cite{patricio2023coherent} however the specificity is on the slightly lower. This could be accounted for by our use of lower resolution.
\begin{table}[!h]
\centering
\begin{tabular}{|l|l|l|l|l|}
    \hline
    Feature & Acc. & \shortstack{F1\\score} &  \shortstack{Acc.\\(Super.)} & \shortstack{F1-Score\\(Super.)}\\\hline
    PN\_atypical &	70 &	0.63 & 81 & 0.76\\
    BWV &	72 &	0.64 & 82 & 0.75\\
    VS\_dotted &	80	& 0.53& 89 & 0.67\\
    VS\_linear &	93	& 0.48& 92 & 0.58\\
    PIG\_diff &	67	& 0.65 & 74 & 0.68\\
    PIG\_local &	88	& 0.47& 91 & 0.57\\
    STR\_irr &	68 &	0.59& 75 & 0.68\\
    DaG\_irr &	65 &	0.64& 69 & 0.76\\
    RS\_blue	& 67 &	0.52& 77 & 0.64\\
    RS\_white &	94 &	0.6& 96 & 0.67\\
    RS\_comb &	78 &	0.58& 88 & 0.64\\\hline
    Melanoma & 80 &0.69  & 87 & 0.77\\\hline
\end{tabular}
\caption{Feature wise accuracy for each Feature discovered using clustering using cetroids as the initial guess.}
\label{table_accuracy_f1}
\end{table}

\subsection{Examination of Extracted Concept Vectors}

Our objective in this experiment was straightforward: we aimed to verify whether the feature representations discovered through our method align with the actual features we intended to identify, and to determine the perturbation level at which each feature is most prominently expressed in the perturbed images.

To this end, we generated 50 images for each perturbation magnitude ($\alpha = 10, 25, 40$) and for each class. These generated images were then fed into the trained ResNet model, allowing us to compute the average classification score for each feature at each perturbation level. The results are presented in Table~\ref{table_concept_vector}, which helps us understand how classification scores vary with increasing perturbation. Ideally, we expect the classification score to increase proportionally with the perturbation magnitude.

From Table~\ref{table_concept_vector}, we observe that for the majority of the eleven features, the classification score from the ResNet model increases as the perturbation magnitude ($\alpha$) increases. This strongly suggests that the extracted Concept Activation Vectors (CAVs) correspond well to the intended feature expressions in the images. Furthermore, six out of the eleven features achieve an average classification score greater than 0.5 for their respective classes, indicating that these CAVs are effective representations of the features.

Interestingly, the feature RS\_white exhibits a unique behavior: its classification score initially increases and then decreases. This anomaly may be due to the sensitivity of the corresponding CAV—excessive perturbation could result in images that are overly distorted and thus harder for the ResNet to recognize. As shown in Table~\ref{table_feat_perturb_2}, at $\alpha = 40$, the perturbation significantly alters the skin lesion itself. This distortion likely affects other generated images for this feature, leading to a decline in classification score at higher perturbation levels.

Tables~\ref{table_feat_perturb} and~\ref{table_feat_perturb_2} illustrate the perturbations applied to various features for a particular non-malignant skin lesion, which initially had negative values for each feature. The table also includes examples of skin lesions with positive expression of that particular feature. This image was perturbed using the discovered CAVs at three different values of $\alpha$. From the perturbed images, we observe that each CAV modifies a specific feature. Most CAVs significantly alter the original image while preserving many of its original characteristics—an advantage of using the Diffusion Autoencoder (DiffAE). However, we also note that some unrelated features are affected, such as the addition of a circular frame in certain perturbed images.

\begin{table}[!h]
\centering
\begin{tabular}{|l|l|l|l|}
    \hline
  &\multicolumn{3}{|c|}{Perturbation ($\alpha$)}\\ \cline{2-4}
    Feature & 10 & 25 &  40 \\\hline
    PN\_atypical & 0.13	 & 0.56	 & 0.70\\
    BWV & 0.21	 &	0.45 & 0.48\\
    VS\_dotted & 0.06 & 0.12 & 0.25\\
    VS\_linear & 0.03& 0.16  & 0.21\\
    PIG\_diff &	0.34 & 0.61 & 0.71\\
    PIG\_local & 0.02 & 0.06  & 0.15\\
    STR\_irr &	0.28 & 0.54 & 0.64 \\
    DaG\_irr &	0.05 & 0.25	& 0.65\\
    RS\_blue	& 0.18 & 0.48	 & 0.58\\
    RS\_white &	0.25 & 0.41 & 0.16\\
    RS\_comb &	0.15 &	0.38 & 0.55\\\hline
    Melanoma & 0.31 &  0.61 & 0.75\\\hline
\end{tabular}
\caption{Feature wise transformation of Non-Melanoma Class to Melanoma Class using the discovered Concept Vectors}
\label{table_concept_vector}
\end{table}

\subsection{Quality of Counter Factual Explanations}


It is important to establish that the perturbed images generated using our method appear realistic and closely resemble the original dataset. To evaluate this, we first generated 50 images for each feature perturbation using the corresponding Concept Activation Vectors (CAVs). These generated images were then compared to the original dataset, Derm7pt. For benchmarking purposes, we also generated images using the DiffAE model and computed their Fréchet Inception Distance (FID) scores.

Table~\ref{table_realism} presents the FID scores achieved by each of the discovered CAVs. From this table, we observe that the FID scores corresponding to the different features are comparable to those of the images generated by DiffAE. However, the FID scores for the perturbed images tend to be consistently slightly higher, indicating a modest reduction in realism relative to the baseline generated images.
\begin{table}[h!]
\centering
    \begin{tabular}{|l|l|} \hline
          &\shortstack{$\downarrow$ FID Score \\( $\alpha=40$)}\\ \hline
        Generated Image & 10\\\hline
        PN\_atypical &	12  \\
        BWV &	15\\
        VS\_dotted &	16	\\
        VS\_linear &	19	\\
        PIG\_diff &	12	\\
        PIG\_local & 19\\
        STR\_irr &	19\\
        DaG\_irr &	11 \\
        RS\_blue	& 16 \\
        RS\_white &	17 \\
        RS\_comb &	19 \\\hline
        Melanoma &	15 \\\hline
        
    \end{tabular}
    \caption{Quality Comparison}
\label{table_realism}
\end{table}

\begin{table*}[h!]
\centering
\begin{tabular}{|l|p{2.2cm}  p{2.2cm}  p{2.2cm}  p{2.2cm}|}
    \hline
    &\multicolumn{4}{|c|}{Perturbation ($\alpha$)}\\\cline{2-5}
    \shortstack{Feature\\(along with \\example image)} & Org. & 10 & 25 &  40 \\\hline
    \shortstack{\includegraphics[width=0.9in]{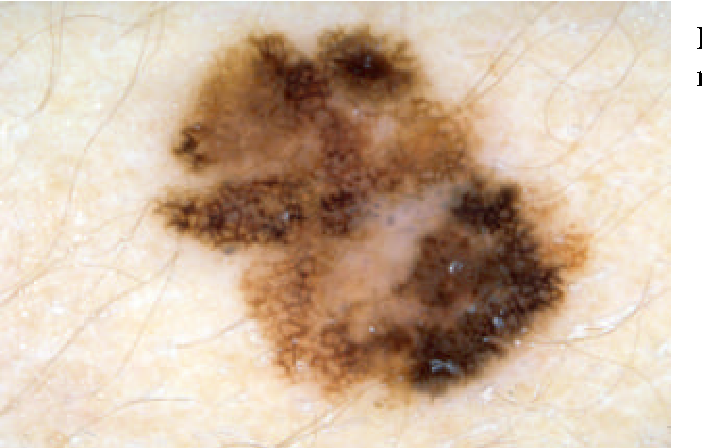}\\PN\_atypical} & \multicolumn{4}{|c|}{ \includegraphics[width=4in]{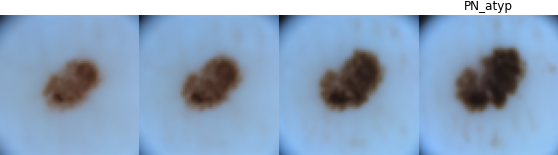}}\\
    \shortstack{\includegraphics[width=0.9in]{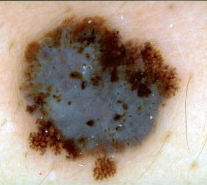}\\BWV} &	\multicolumn{4}{|c|}{ \includegraphics[width=4in]{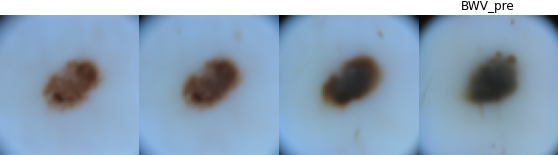}}\\
    \shortstack{\includegraphics[width=0.9in]{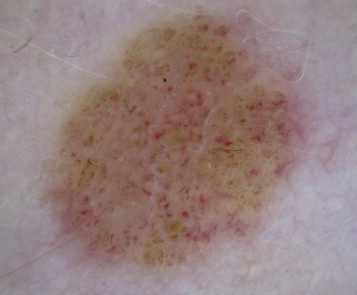}\\VS\_dotted} &\multicolumn{4}{|c|}{ \includegraphics[width=4in]{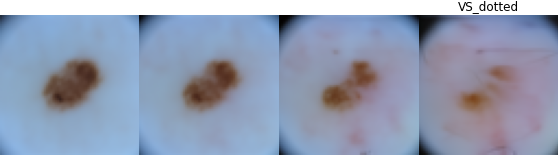}}\\
    \shortstack{\includegraphics[width=0.9in]{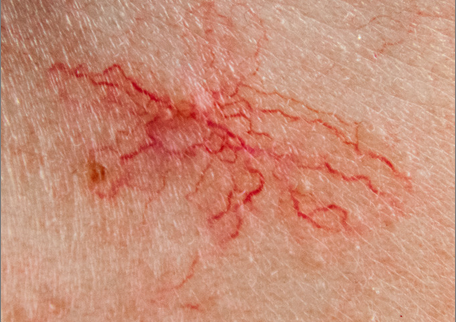}\\VS\_linear} &\multicolumn{4}{|c|}{ \includegraphics[width=4in]{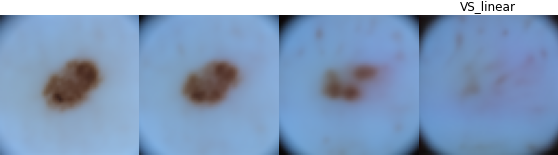}}\\
    \shortstack{\includegraphics[width=0.9in]{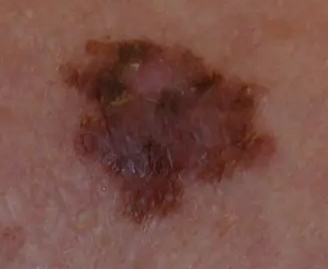}\\PIG\_diff} &	\multicolumn{4}{|c|}{ \includegraphics[width=4in]{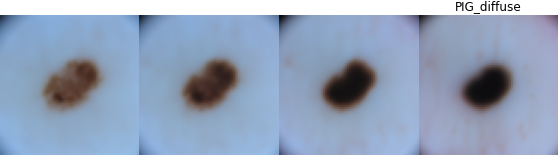}} \\
    \shortstack{\includegraphics[width=0.9in]{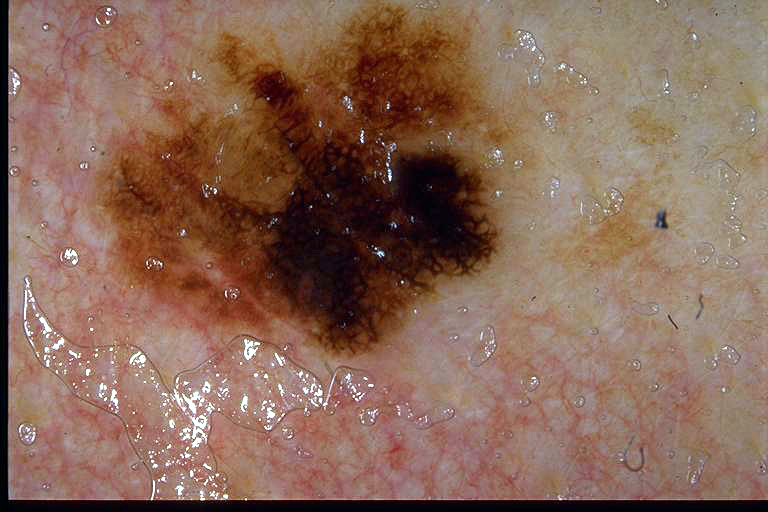}\\PIG\_local} & \multicolumn{4}{|c|}{ \includegraphics[width=4in]{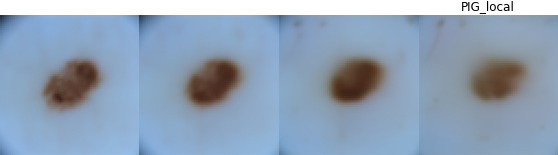}}\\
    \shortstack{\includegraphics[width=0.9in]{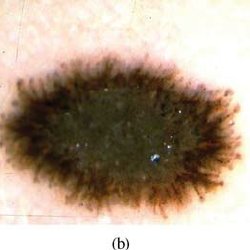}\\STR\_irr} & \multicolumn{4}{|c|}{ \includegraphics[width=4in]{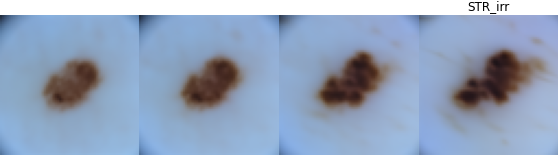}}\\ \hline
\end{tabular}
\caption{Feature wise transformation of Non-Melanoma Class to Melanoma Class using the discovered Concept Vectors}
\label{table_feat_perturb}
\end{table*}

\begin{table*}[h!]
\centering
\begin{tabular}{|l|p{2.3cm} p{2.3cm} p{2.3cm} p{2.3cm}|}
    \hline
    &\multicolumn{4}{|c|}{Perturbation ($\alpha$)}\\\cline{2-5}
    Feature & Org. & 10 & 25 &  40 \\\hline
    \shortstack{\includegraphics[width=0.9in]{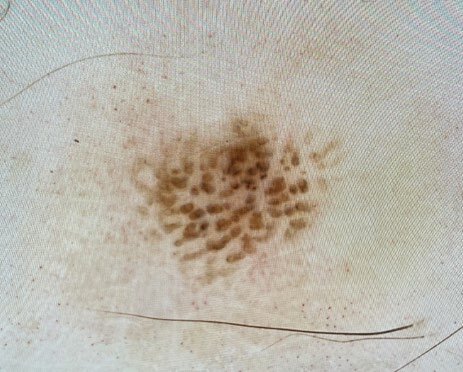}\\DaG\_irr} & \multicolumn{4}{|c|}{ \includegraphics[width=4in]{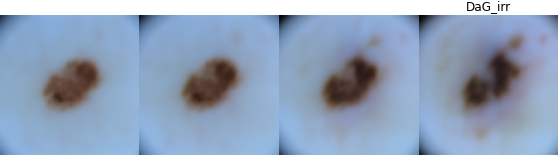}}\\
    \shortstack{\includegraphics[width=0.9in]{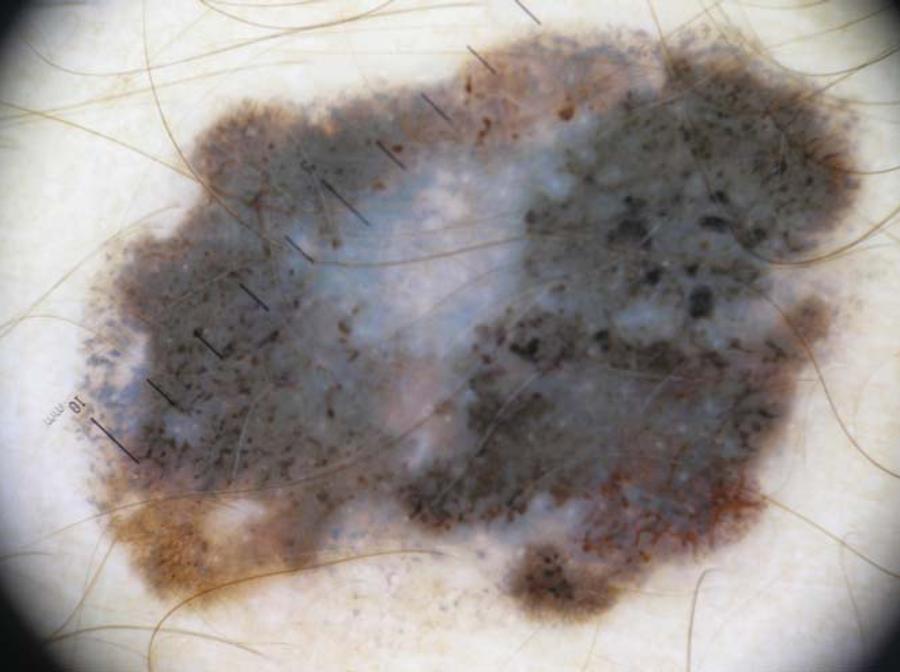}\\RS\_blue} & \multicolumn{4}{|c|}{ \includegraphics[width=4in]{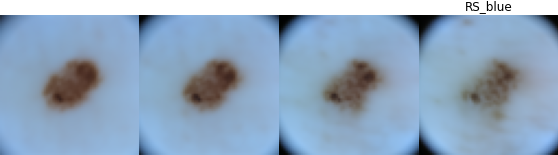}}\\
    \shortstack{\includegraphics[width=0.9in]{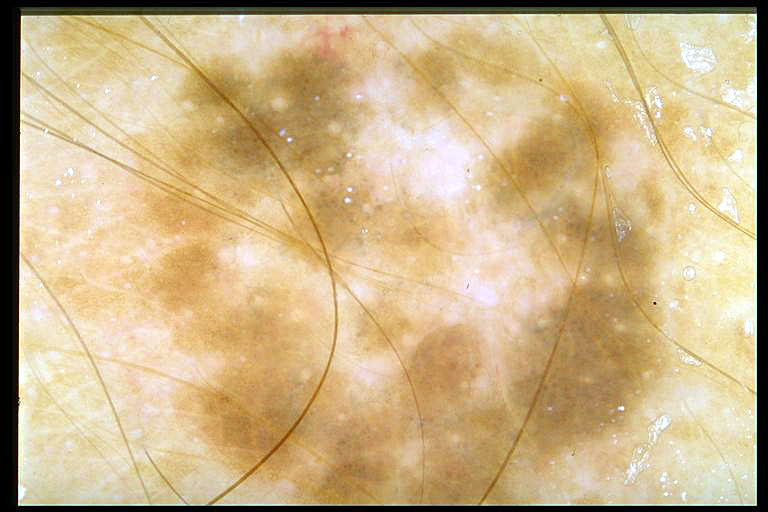}\\RS\_white} & \multicolumn{4}{|c|}{ \includegraphics[width=4in]{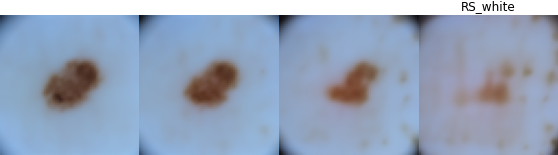}}\\
    \shortstack{\includegraphics[width=0.9in]{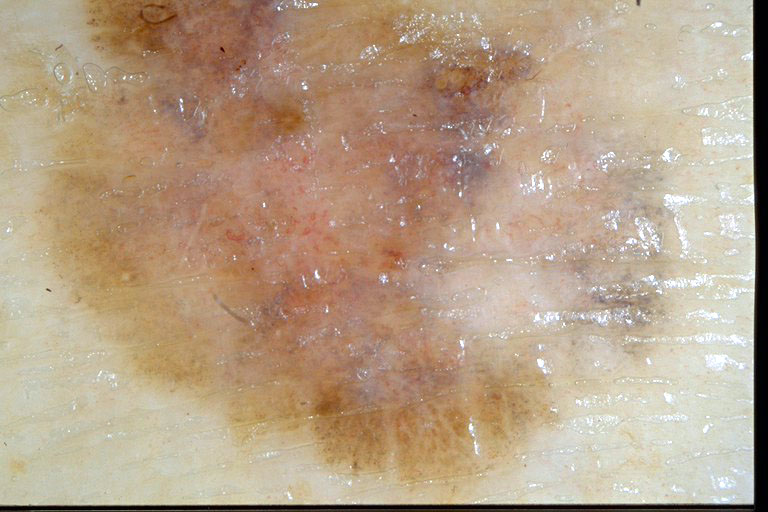}\\RS\_comb} & \multicolumn{4}{|c|}{ \includegraphics[width=4in]{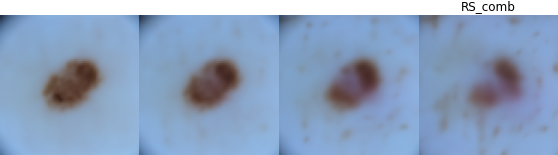}}\\\hline
    \shortstack{\includegraphics[width=0.9in]{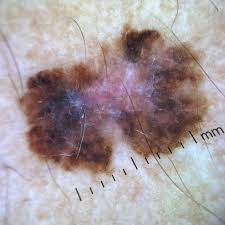}\\Melanoma} & \multicolumn{4}{|c|}{ \includegraphics[width=4in]{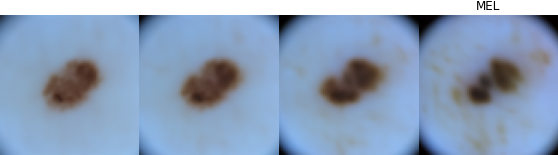}}\\\hline
\end{tabular}
\caption{Feature wise transformation of Non-Melanoma Class to Melanoma Class using the discovered Concept Vectors}
\label{table_feat_perturb_2}
\end{table*}

\section{Conclusion}

We proposed an explainable framework for melanoma classification that integrates diffusion-based autoencoding, clustering, and concept activation vectors (CAVs) to provide clinically meaningful interpretations. Our approach achieved a sensitivity of \textbf{0.55} and specificity of \textbf{0.86} for melanoma classification, demonstrating competitive performance while maintaining interpretability.

Three key findings emerged: 
\begin{enumerate}
    \item \textbf{GMM Clustering} using Gaussian Mixture Models generated pseudo-labels closely aligned with supervised ResNet predictions, validating concept discovery without full reliance on labeled data.
    \item \textbf{CAV-based perturbations} captured most clinically relevant dermoscopic features, with six of eleven features achieving an average classification score above 0.5. Increasing perturbation strength amplified target feature expression and melanoma likelihood, though subtle features remain harder to isolate.
    \item \textbf{Counterfactual explanations} were visually plausible, supported by FID scores comparable to DiffAE outputs, despite minor artifacts.
\end{enumerate}

Limitations include difficulty disentangling subtle patterns and occasional unintended changes during perturbations. Future work will refine clustering, improve feature isolation, and validate through clinician-in-the-loop studies. Overall, this framework shows that combining generative modeling with concept-based reasoning can bridge the gap between good performance and interpretability, paving the way for transparent, clinically aligned AI systems.



\bibliography{aaai2026}

\newpage
\appendix
\onecolumn
\section{Appendix}
\label{appendix:features}
\subsection{Drem7pt Features for Melanoma Classification}
Dermoscopic features such as atypical pigment network, blue-whitish veil, irregular streaks, and regression structures play a critical role in melanoma classification because they capture clinically validated visual patterns associated with malignant transformation. These features are not arbitrary—they are derived from dermatological diagnostic criteria like the 7-point checklist, which has been widely adopted in clinical practice. Incorporating these features into machine learning models enhances diagnostic accuracy by leveraging domain-specific knowledge rather than relying solely on raw pixel data.

From an explainability perspective, these features provide interpretable anchors for model decisions. When a model predicts melanoma based on the presence of an atypical pigment network or blue-whitish veil, clinicians can correlate the output with established medical reasoning, increasing trust and transparency. This is especially important in healthcare AI, where black-box predictions can hinder adoption. By mapping predictions to recognizable dermoscopic structures, models become more clinically meaningful, enabling better human-AI collaboration and facilitating regulatory compliance.

\begin{table}[H]
\centering
\begin{tabular}{|l|l|p{9cm}|}
\hline
\textbf{Abv. Feature} & \textbf{Feature Name} & \textbf{Feature Explanation} \\
\hline
PN\_atypical & Pigment Network – Atypical & Irregular or broken pigment network indicating abnormal melanocytic growth. \\
BWV & Blue-Whitish Veil & Diffuse blue-white area suggesting deep dermal melanoma infiltration. \\
VS\_dotted & Vascular Structures – Dotted & Small, round red dots representing dotted blood vessels often seen in melanoma. \\
VS\_linear & Vascular Structures – Linear & Thin, irregular linear vessels associated with malignant lesions. \\
PIG\_diff & Pigmentation – Diffuse & Uniform spread of pigmentation across the lesion without clear structure. \\
PIG\_local & Pigmentation – Localized & Pigment concentrated in specific areas, indicating focal melanocytic activity. \\
STR\_irr & Streaks – Irregular & Uneven radial streaks at lesion periphery, often linked to melanoma growth. \\
DaG\_irr & Dots and Globules – Irregular & Unevenly distributed dots/globules suggesting atypical melanocytic nests. \\
RS\_blue & Regression Structures – Blue & Blue-gray areas indicating regression or fibrosis within the lesion. \\
RS\_white & Regression Structures – White & White scar-like areas showing regression or immune response in melanoma. \\
RS\_comb & Regression Structures – Combined & Presence of both blue-gray and white regression areas in the same lesion. \\
\hline
\end{tabular}
\caption{Derm7pt Features for Melanoma Classification}
\label{tab:derm7pt_features}
\end{table}

\end{document}